\documentclass[letterpaper]{article} 
\PassOptionsToPackage{table}{xcolor}
\usepackage{aaai2027}  
\usepackage[hyphens]{url}  
\usepackage{graphicx} 
\usepackage{natbib}  
\usepackage{caption} 
\usepackage{algorithm}

\usepackage{newfloat}
\usepackage{listings}
\DeclareCaptionStyle{ruled}{labelfont=normalfont,labelsep=colon,strut=off} 
\floatstyle{ruled}
\newfloat{listing}{tb}{lst}{}
\floatname{listing}{Listing}

\usepackage{booktabs}

\usepackage{xspace}
\usepackage{amsmath}
\usepackage{amssymb}
\usepackage{booktabs}
\usepackage{algpseudocode}
\PassOptionsToPackage{table}{xcolor}
\usepackage{tcolorbox}
\tcbuselibrary{theorems,breakable}
\newcommand{\algName}{BIRD\xspace}
\newcommand{\algNameLong}{Behavioral Inference and Reasoning Distillation\xspace}
\newtcbtheorem[number within=section]{promptbox}{Prompt}{
  breakable,
  colback=gray!10,
  colframe=gray!50,
  fonttitle=\bfseries,
}{prompt}

\newcommand{\minisection}[1]{\vspace{0.05in} \noindent {\bf #1} \ }

\usepackage{todonotes}

\title{\algName: On-Policy Reasoning Distillation for Efficient Embodied AI}
\author{
    Alessandro Sestini\textsuperscript{\rm 1 }\corresponding\equalcontrib, 
    Florian Fuchs\textsuperscript{\rm 2},
    Joakim Bergdahl\textsuperscript{\rm 2},
    Amir Baghi\textsuperscript{\rm 2},
    Jean-Philippe Barrette-LaPierre\textsuperscript{\rm 2},
    Linus Gisslén\textsuperscript{\rm 2}
}
\affiliations{
    \textsuperscript{\rm 1} Embark Studios, 
    \textsuperscript{\rm 2} Electronic Arts (EA)\\

    Stockholm, Sweden\\
    alessandro.sestini@embark-studios.com, \{ffuchs, jberdahl, abaghi, jbarrettelapierre, lgisslen\}@ea.com
}

\begin{document}

\maketitle

\begin{abstract}
Large Language Models (LLMs) have demonstrated strong reasoning capabilities that raise hopes for their use for embodied AI. However, their computational cost limits real-time, on-device deployment. Smaller models provide efficiency but fall short on reasoning-intensive tasks. We propose \algNameLong (\algName), an on-policy online distillation framework that transfers reasoning from LLM teachers to efficient small language-action models. \algName introduces a dual-head architecture comprising a non-autoregressive action head and an autoregressive reasoning head, jointly optimized through DAgger-style supervision. By distilling both action distributions and reasoning traces from the teacher and using the reasoning loss as a regularizer, we show that \algName improves the decision-making ability of the single action head, enabling fast, single-step inference at test time. To improve robustness and generalization, we incorporate automatic task and prompt generation during training. We evaluate our approach in two simulation environments for robotics and embodied AI. Our approach outperforms prior distillation approaches, achieving higher task success rates while reducing compute requirements and memory usage compared to the teacher models. Our results suggest that on-policy online distillation with joint reasoning-action training is an effective approach for building efficient and generalizable embodied agents.
\end{abstract}

\begin{figure*}
    \centering
    \includegraphics[width=0.9\linewidth]{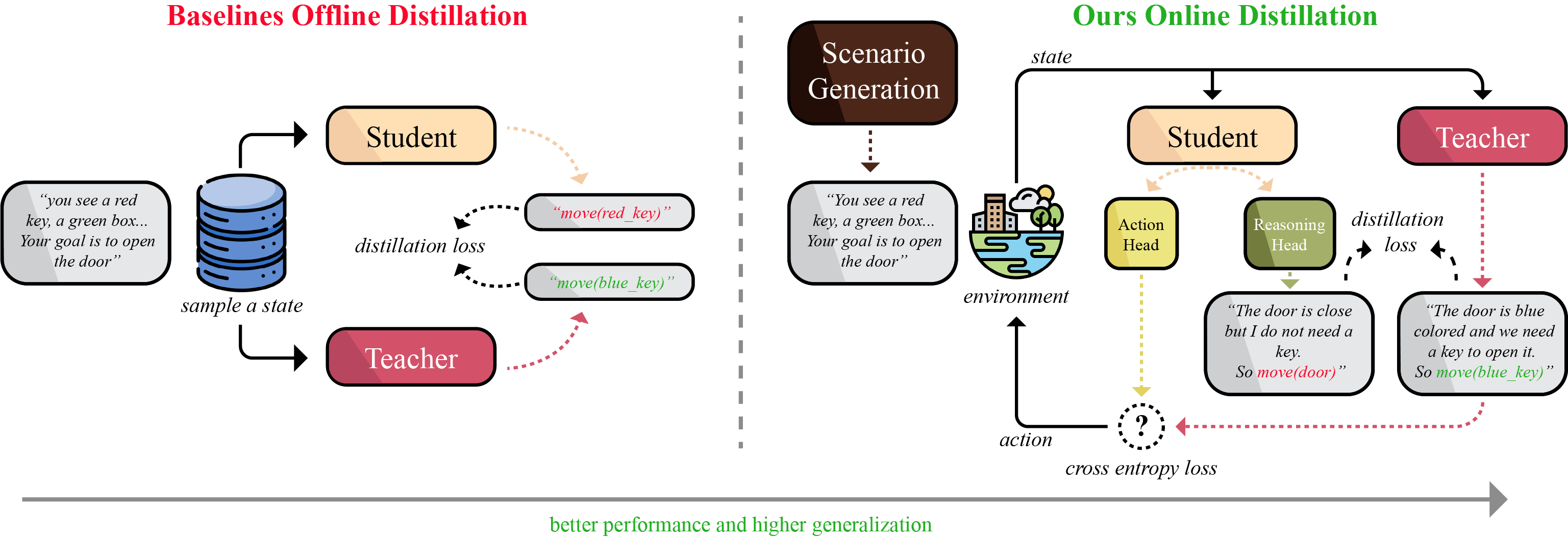}
    \caption{\textbf{Comparison of \algName with state-of-the-art methods.} The left side shows baseline methods, which typically use a fixed offline dataset to distill a teacher LLM into a student SLM. Embodied AI agents trained with such methods often generalize poorly, even though generalization is crucial for real-world applications. The right side shows \algName, which combines on-policy, online distillation with a dual-head student to provide fast and accurate inference, including on tasks not seen during training.}
    \label{fig:approach}
\end{figure*}

\section{Introduction}
\label{sec:introduction}
Large Language Models (LLMs) and Visual Language Models (VLMs) have demonstrated remarkable capabilities in reasoning-intensive tasks. Notable examples of LLM-based embodied AIs have been employed for robot manipulation~\cite{honerkamp2024language,rana2023sayplan}, autonomous driving~\cite{omama2023alt,li2024driving}, video games~\cite{hu2025lmgame,hosch2026hierarchical}, and exploration and mapping tasks~\cite{jiang2025multimodal}. With their internet-scale semantic knowledge and the ability to solve a wide range of robotic tasks with few in-context prompts, LLMs and VLMs have become compelling solutions to these problems, not only because of their reasoning capabilities but also because of their potential for human–computer interaction.~\cite{yang2024human}.

However, the scale of LLMs imposes significant computational demands, often leading to practical limitations in the aforementioned use cases. In real-world applications, LLMs are required to operate on capacity-constrained, off-the-shelf devices with limited compute capabilities, such as robotic hardware or consumer video game consoles.

General-purpose Small Language Models (SLMs) and Small Action Models (SAMs) have recently gained interest in the research community. Although they are trained on the same large, internet-scale dataset, they are not effective for embodied AI tasks~\cite{ha2023scaling}. Their poor performance in planning domains has limited their widespread adoption. Similarly, a large number of approaches leverage closed-source models such as GPT, Claude, and others~\cite{chen2023open,rana2023sayplan,dai2024optimal}. These approaches are relatively feasible in research domains, but the use of closed-source models limits their large-scale application because of their high cost and high network latency. In this paper, we argue that solving specific embodied AI tasks does not require the broad semantic knowledge provided by closed-source LLMs. Instead, an SLM only needs to acquire deep, task-specific knowledge tailored to the problem it aims to tackle~\cite{subramanian2025small}.

To address the aforementioned challenges, distillation techniques such as PRISM~\cite{ravichandran2025distilling} have recently been proposed. These state-of-the-art methods aim to transfer the reasoning capabilities of LLMs to smaller models, such as SLMs or SAMs, that can operate efficiently on-device for embodied AI tasks. In parallel, standard Fine-Tuning (FT) strategies and Parameter-Efficient Fine-Tuning (PEFT) methods, such as Low-Rank Adaptation (LoRA), have been combined with distillation techniques to further improve training efficiency and performance~\cite{hu2022lora}. Despite these advances, state-of-the-art approaches face two key limitations. First, due to their autoregressive nature, inference remains relatively slow. As these models rely on sequential reasoning, action generation is delayed until the reasoning process is complete. Second, state-of-the-art methods struggle with generalization. One example is human interactions: human users often exhibit diverse, non-standard behaviors and engage in unpredictable ways, requiring embodied AI systems to handle a wide range of unforeseen scenarios. Appendix~\ref{app:related} provides a more comprehensive discussion of the related literature.

In this paper, we propose \algNameLong (\algName), an on-policy, online distillation approach for language-based embodied AI. Starting from a high-performing teacher LLM model, \algName trains a student SAM with two parallel heads that share the same pre-trained backbone. The first is an autoregressive reasoning head, which focuses on understanding and interpreting the environmental context while generating both an action and its associated rationale, in line with existing state-of-the-art approaches. The second is a non-autoregressive head that directly predicts an action token, sampled from a limited distribution consisting only of the valid actions available to the agent within the environment. During the training phase, the two heads are jointly trained, with the reasoning loss serving as a regularizer for the action head. Unlike state-of-the-art approaches that collect training data using the teacher model, \algName employs an on-policy, online, DAgger-style training framework in which the student performs actions in the environment, while the teacher corrects them. This approach helps recovery when the agent is in faulty states and mitigates distributional shift problems. Finally, \algName automatically generates new training tasks and prompts, similar to the PRISM approach, enabling student agents to be trained without human intervention. Figure~\ref{fig:approach} provides an overview of our approach and the baselines.

In summary, our contributions are as follows. First, we formulate embodied LLM distillation as an on-policy correction problem; the student collects rollouts in the environment, while the teacher labels the student-visited states with corrected actions and rationales. This directly targets the distribution shift between teacher-generated demonstrations and student execution. Second, we propose a dual-head student architecture in which an autoregressive reasoning head and a non-autoregressive action head are jointly trained, while only the action head is used for low-compute deployment. We show that this joint training has a benefit for an action-head only inference setting. Third, we empirically isolate the effects of on-policy correction, reasoning supervision, and automatic goal generation across two language-based embodied environments, showing that the combination improves generalization over an offline PRISM-style baseline. Fourth, we quantify the inference-time benefit of replacing autoregressive action generation with a single-pass action head.

\section{Method Proposal}
\label{sec:method}
In this section, we first define the preliminaries to help readers understand the following concepts. Next, we describe \algName, an algorithm that uses a dual-head architecture and on-policy, online training while requiring minimal human intervention to distill an LLM into a SAM. 

\subsection{Preliminaries}
\label{sec:preliminaries}
We formulate language-conditioned embodied AI as a Markov Decision Process (MDP), represented by a tuple $(S, A, P, G)$ where $S$ is the state space, $A$ is the action space, $P:S \times A \times S \rightarrow [0,1]$ is the transition-probability function, and $G$ is the goal space; $s \in S$, $a \in A$, and $g \in G$ denote a state, an action, and a goal, respectively. Both $S$ and $G$ are text-based, while $A$ represents high-level actions. For instance, a high-level action for an embodied AI could be ``\textit{move(target)}''. The actuator of the ``\textit{move}'' action, i.e. the policy that outputs low-level actions to accomplish the high-level one, can be hand-scripted or machine learning-based. This setting is often defined as System 1 (the low-level actuator) and System 2 (the high-level planner). In this paper, we do not focus on System 1, but solely on System 2.

In this setting, we assume that we have access to a policy $\pi_{\text{LLM}}(z^*_i|s_i, g_i)$ which, given a state $s_i$ and a goal $g_i$, outputs the optimal response $z^*_i$ at timestep $i$. The response $z^*_i = [r^*_i, a^*_i]$, i.e. $\pi_{\text{LLM}}$ first outputs the reasoning $r^*_i$ and, subsequently, the action $a^*_i$. In the rest of the paper, we will refer to $\pi_{\text{LLM}}$ as ``\textit{the teacher}''. We aim to distill $\pi_{\text{LLM}}$ into $\pi_{\text{SAM}}(\hat{r}_i, \hat{a}_i | s_i, g_i)$, i.e. $\pi_{\text{SAM}}$ outputs the reasoning $\hat{r}_i$ and the action $\hat{a}_i$ concurrently. In the rest of the paper, we will refer to $\pi_{\text{SAM}}$ as ``\textit{the student}''. We seek to train the student $\pi_{\text{SAM}}$ to achieve performance comparable to the teacher's while predicting the action more efficiently by generating it in parallel with reasoning. We emphasize that, in order to get $a^*$, $\pi_{\text{LLM}}$ requires outputting the entire reasoning trace $r^*$ before being able to output the action, whereas $\pi_{\text{SAM}}$ outputs the action $\hat{a}$ and the reasoning trace $\hat{r}$ simultaneously.

\subsection{\algName Architecture}
\label{sec:humminbird_architecture}
$\pi_{\text{SAM}}(s_i, g_i)$ consists of two independent heads: one that directly outputs the action to be executed in the environment, and another that generates the reasoning underlying that action. Both heads share a common backbone, whose weights are initialized from a pre-trained SLM in all our experiments. An overview of the architecture is shown in Figure~\ref{fig:approach}.

\minisection{Action Head.} The action head models a (multi-)categorical distribution over the action space $A$. It is non-autoregressive and, given a $(s_i, g_i)$ pair, directly predicts the action $a_i$. The action head consists of one or more linear layers, depending on whether the action space is discrete or multidiscrete. The final layer has output dimension $|A|$ and is followed by a softmax activation.

\minisection{Reasoning Head.} The reasoning head models a categorical distribution over the vocabulary tokens and follows a standard autoregressive formulation typical of modern language models. Specifically, to generate the reasoning sequence $r_i = [t_1, t_2, \dots, t_T]$, where each $t_k$ is a token, the model predicts tokens sequentially according to $\pi_{\text{SAM}}(t_k \mid s_i, g_i, t_1, \dots, t_{k-1})$. Although the per-token inference cost is comparable, the autoregressive nature of the reasoning head makes it significantly less efficient than the action head when producing the complete output sequence.

Given an online dataset $D=\{ s_i, g_i, z^*_i \}_{i=1}^N$ that we collect during online rollouts, where $\pi_{\text{LLM}}(s_i, g_i) = z^*_i$ and $z^*_i = [r^*_i, a^*_i]$, at a fixed interval during online interaction, we jointly train the action head and the reasoning head. We train the action head to minimize:

\begin{equation}
    \mathcal{L}_{\text{action}} = \mathbb{E}_{(s,g,a^*) \sim D} \left[ - \log \pi_{\text{SAM}}(a^* \mid s,g) \right].
\end{equation}
We found that training with soft labels, rather than hard labels, improves stability and better handles the underlying stochasticity of modern LLMs. To construct soft targets, for each $(s_i, g_i)$, we sample multiple actions from the teacher using a temperature greater than zero, $\{a_i^{*(k)}\}_{k=1}^K \sim \pi_{\text{LLM}}(\cdot \mid s_i, g_i)$, and estimate a target distribution over the action space $A$. The loss for the action head then becomes:
\begin{equation}
\label{eq:action_loss}
    \begin{aligned}
        \mathcal{L}_{\text{action}} = \;    & \mathbb{E}_{(s,g,a^*) \sim D} \Big[ (1 - \lambda)\, \big(- \log \pi_{\text{SAM}}(a^* \mid s,g)\big) \\
                                            &+ \lambda \left( - \sum_{a \in A} \hat{p}(a \mid s,g)\, \log \pi_{\text{SAM}}(a \mid s,g) \right) \Big]
    \end{aligned}
\end{equation}
where $\hat{p}(a \mid s,g) = \frac{1}{K} \sum_{k=1}^K \mathbf{1}[a_i^{*(k)} = a]$ is the empirical action distribution induced by the teacher samples. To obtain the reasoning trace $r^*_i$, we simply use one of the reasoning traces associated with the highest-probability action. For simplicity, in the rest of the paper we will refer to $\{a_i^{*(k)}\}_{k=1}^K$ as $a^*_i$. 

We train the reasoning head to minimize:
\begin{equation}
\label{eq:reasoning_loss}
    \textstyle
    \mathcal{L}_{\text{reason}} = \mathbb{E}_{(s,g,y^*) \sim D} \left[ - \frac{1}{|y|} \sum_{t=1}^{|y|} \log \pi_{\text{SAM}}(y_t^* \mid s,g,y_{<t}^*) \right],
\end{equation}
with $y=[r, a]$. The final loss function is:
\begin{equation}
\label{eq:full_loss}
    \mathcal{L}_\text{total} = \alpha  \mathcal{L}_{\text{action}} + (1 - \alpha) \mathcal{L}_{\text{reason}},
\end{equation}
where $\alpha$ is a hyperparameter. To reduce computational requirements for fine-tuning the SAM, we leverage LoRA training~\cite{hu2022lora}. LoRA adds a low-rank trainable update to pre-trained model weights. At inference time, the updates can be merged with the original weights without incurring any additional cost.

\begin{figure*}
    \centering
    \includegraphics[width=0.8\linewidth]{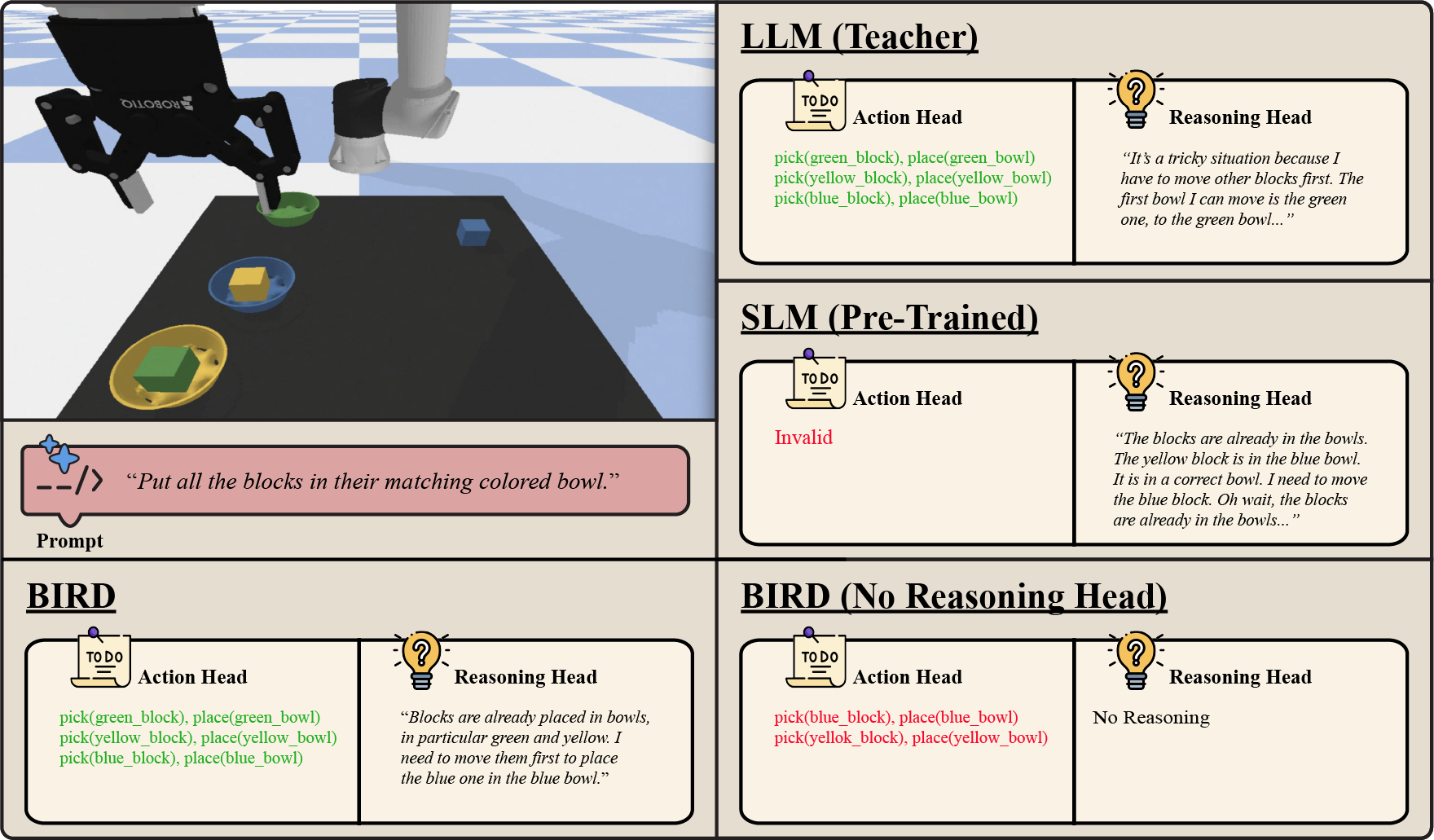}
    \caption{\textbf{Qualitative example of \algName} in the Manipulation environment (see Section~\ref{sec:experiments_setup}), compared with the teacher LLM, the undistilled SLM, and an ablated version of \algName without the dual-head architecture (see Section~\ref{sec:humminbird_architecture}). The generated text has been paraphrased for brevity. \algName exhibits qualitative behavior comparable to that of the teacher LLM, whereas the undistilled pre-trained SLM frequently gets stuck in an infinite loop, producing invalid actions. Finally, the action-head-only ablation fails on tasks that require non-trivial reasoning about the environment state.
}
    \label{fig:qual_example}
\end{figure*}

\subsection{\algName Training}
\label{sec:hummingbird_training}
This section describes all the steps of the \algName training pipeline. Most state-of-the-art approaches, such as PRISM~\cite{ravichandran2025distilling}, collect the dataset $D$ by running the teacher in the environment. We argue that this approach is suboptimal compared with using the SAM to collect rollouts and the teacher to correct the student’s actions in an on-policy fashion~\cite{agarwal2024policy}. Algorithm \ref{alg:hummingbird} in Appendix~\ref{app:algorithm} shows the pseudo-code of the entire training procedure of \algName.

\minisection{online Training.} 
Following the DAgger approach~\cite{ross2011reduction}, we begin training by initializing the action head of a pre-trained $\pi_\text{SAM}$ with random weights, while retaining the pre-trained weights of the reasoning head. For each episode, we sample a goal $g$ that remains fixed throughout the episode. The goal-generation procedure is described below. For each episode, we collect a rollout using the action head of $\pi_\text{SAM}$:
\begin{equation}
\mathcal{R} = \{s_i, \hat{a_i}, s_i^\prime, g\}_{i=1}^T, \quad \quad \hat{a_i} \sim \pi_\text{SAM}(s_i, g),
\end{equation}
where $T$ is the horizon of the episode. Note that it is not necessary to output $\hat{r_i}$ during rollout generation, making the dataset collection more efficient. In contrast to prior approaches that rely on $\pi_{\text{LLM}}$ to generate trajectories, we instead use $\pi_{\text{SAM}}$ in the environment to collect transitions. While querying $\pi_{\text{LLM}}$ would yield only optimal trajectories, assuming it represents an optimal policy, \algName also gathers sub-optimal trajectories, thereby increasing the coverage of dataset $D$. In practice, we found that a mixed policy improves training stability: at each step, we sample the expert action $a^* \sim \pi_{\text{LLM}}$ with probability $\beta$, and otherwise the student action, where $\beta \to 0$.

During policy training, we first use $\pi_{\text{LLM}}$ to correct the actions executed by the student and to obtain the reasoning trace:
\begin{equation}
    \mathcal{R}^* = \{s_i, a^*_i, r^*_i, s_i^\prime, g\}_{i=1}^T, \quad \quad a^*_i, r^*_i \sim \pi_\text{LLM}(s_i, g).
\end{equation}
Note that the transition $(s_i, s_i^\prime)$ is not generated by the teacher, but by the student (or by the teacher with probability $\beta$ when $\beta > 0$). The teacher provides a corrected action for the state associated with this transition. This is similar to DAgger, except that we use $\pi_\text{LLM}$, rather than a human, as the expert. As stated in Section \ref{sec:humminbird_architecture}, during the correction step, we sample the teacher multiple times to construct soft targets. After correction, we update the dataset $D = D \cup R^*$.

\minisection{Goal Generation.} At the beginning of each episode, we sample a goal $g$. With probability $\gamma$, the goal is drawn from a pre-defined set of environment goals. Otherwise, it is generated by an LLM following the PRISM framework~\cite{ravichandran2025distilling}. Specifically, we define the goal generator as $g \sim G_{\text{LLM}}(s_0, p_g)$, where $s_0$ is the initial state of the episode and $p_g$ is a pre-defined prompt. In all our experiments, we reuse the teacher model as the goal generator, i.e., $G_{\text{LLM}} = \pi_{\text{LLM}}$. To improve generalization and reduce overfitting, we further augment each goal by generating a variation $\hat{g} = G_{\text{LLM}}(g, p_v)$, where $p_v$ is a pre-defined variation prompt. As observed by PRISM, this strategy reduces the amount of human supervision required, as users only need to provide a small set of initial environment goals together with the prompts $p_g$ and $p_v$.

\subsection{\algName Inference}
\label{sec:hummingbird_inference}

Although \algName is designed primarily to discard the reasoning head in favor of the action head, it supports several inference modes for generating actions:

\begin{enumerate}
    \item \textbf{Action Head Only}: the reasoning head is discarded, and only the action head is used, enabling fast, non-autoregressive inference;
    
    \item \textbf{Reasoning Head Only}: the action head is discarded, and only the reasoning head is used, resulting in slower, autoregressive inference. Assuming that the two heads are consistent, we argue that this mode is the least effective and efficient; and 
    
    \item \textbf{Action and Reasoning Heads}: since the two heads run in parallel, both can be used simultaneously -- in a single forward pass, the action head outputs the action, while the reasoning head generates the corresponding rationale as the agent executes the action in the environment.
\end{enumerate}

We argue that \algName is most effective under inference mode (1). In Section~\ref{sec:experiments_agreement}, we analyze the agreement between the action and reasoning heads, which is particularly relevant for inference modes (2) and (3).

\begin{table*}
    \centering
    \scalebox{0.85}
    {
    \begin{tabular}{lc||ccc}
         \toprule
         Training Task            & LLM (teacher)         & SLM (pre-trained)     & PRISM \cite{ravichandran2025distilling}      & \textbf{\algName (Ours)}  \\
         \midrule 
         BabyAI-Text // goto             &  $\phantom{0}92.96 \pm \phantom{0}4.98$      & $\phantom{00}0.00 \pm \phantom{0}0.00$        & $\phantom{0}82.66 \pm \phantom{0}3.29$        & $\mathbf{\phantom{0}92.73 \pm \phantom{0}1.75}$        \\
         BabyAI-Text // pickup           &  $\phantom{0}85.37 \pm \phantom{0}0.85$      & $\phantom{00}0.00 \pm \phantom{0}0.00$        & $\phantom{0}78.00 \pm \phantom{0}6.00$        & $\mathbf{\phantom{0}85.86 \pm \phantom{0}1.19}$        \\
         BabyAI-Text // pickup and drop  &  $\phantom{0}80.90 \pm \phantom{0}2.48$      & $\phantom{00}0.00 \pm \phantom{0}0.00$        & $\phantom{0}66.66 \pm \phantom{0}4.49$        & $\mathbf{\phantom{0}79.52 \pm \phantom{0}2.16}$        \\
         BabyAI-Text // open             &  $\phantom{0}50.19 \pm \phantom{0}2.48$      & $\phantom{00}0.00 \pm \phantom{0}0.00$        & $\phantom{0}18.00 \pm \phantom{0}3.00$        & $\mathbf{\phantom{0}51.66 \pm \phantom{0}1.95}$        \\
         \midrule
         Manipulation                    & $\phantom{0}76.15 \pm \phantom{0}0.81$    & $\phantom{00}0.00 \pm \phantom{0}0.00$    &  $\phantom{0}72.33 \pm \phantom{0}9.12$   & $\mathbf{\phantom{0}74.53 \pm \phantom{0}2.98}$        \\
         \bottomrule
    \end{tabular}
    }
    \caption{\textbf{Overall performance of \algName in the training tasks.} The numbers represent the success rate; higher values are better. Although \algName is primarily designed to improve generalization, it outperforms all baselines and achieves performance similar to that of the teacher LLM. Notably, the undistilled SLM (i.e. the starting point of \algName) fails to produce any meaningful interactions with the environment. For \algName, we use only the action-head (inference mode (1)).}
    \label{tab:training_performance}
\end{table*}

\begin{table*}
    \centering
    \scalebox{0.85}
    {
    \begin{tabular}{lc||ccc}
         \toprule
         Evaluation Task            & LLM (teacher)         & SLM (pre-trained)     & PRISM \cite{ravichandran2025distilling}       & \textbf{\algName (Ours)}  \\
         \midrule 
         BabyAI-Text // goto               & $\phantom{0}66.23 \pm \phantom{0}3.30$    & $\phantom{00}0.00 \pm \phantom{0}0.00$    &  $\phantom{0}59.00 \pm \phantom{0}6.37$   & $\mathbf{\phantom{0}69.33 \pm \phantom{0}5.45}$        \\
         BabyAI-Text // pickup             & $\phantom{0}65.07 \pm \phantom{0}3.44$    & $\phantom{00}0.00 \pm \phantom{0}0.00$    &  $\phantom{0}46.50 \pm \phantom{0}2.50$   & $\mathbf{\phantom{0}58.33 \pm \phantom{0}9.03}$       \\
         BabyAI-Text // pickup and drop    & $\phantom{0}42.05 \pm \phantom{0}3.85$    & $\phantom{00}0.00 \pm \phantom{0}0.00$    &  $\phantom{0}39.33 \pm \phantom{0}3.09$   & $\mathbf{\phantom{0}45.33 \pm \phantom{0}8.05}$        \\
         BabyAI-Text // open               & $\phantom{0}22.18 \pm \phantom{0}3.16$    & $\phantom{00}0.00 \pm \phantom{0}0.00$    &  $\phantom{0}15.50 \pm \phantom{0}1.50$   & $\mathbf{\phantom{0}25.66 \pm \phantom{0}5.73}$        \\
         \midrule
         Manipulation                      & $\phantom{0}72.72 \pm \phantom{0}2.58$    & $\phantom{00}0.00 \pm \phantom{0}0.00$    &  $\phantom{0}49.25 \pm \phantom{0}1.75$   & $\mathbf{\phantom{0}65.00 \pm \phantom{0}4.50}$         \\
         \bottomrule
    \end{tabular}
    }
    \caption{\textbf{Overall performance of \algName in the evaluation tasks.} These tasks have unseen goals during training and are more difficult in general. The numbers represent the success rate; higher values are better. Similar to Table~\ref{tab:training_performance}, our \algName approach outperforms the main baseline, PRISM, across all evaluated tasks, sometimes even surpassing the teacher. Similar to Table~\ref{tab:training_performance}, the undistilled SLM (i.e. the starting point of \algName) fails to produce meaningful results. For \algName, we use only the action-head (inference mode (1)).}
    \label{tab:evaluation_performance}
\end{table*}

\section{Distilling with \algName}
\label{sec:experiments}
In this section, we evaluate \algName's distillation capabilities in embodied AI tasks. First, we evaluate effectiveness: can \algName distill an LLM's knowledge into a SAM that achieves performance comparable to the teacher? Second, we evaluate generalization: can models trained with \algName generalize to unseen goals and starting scenarios? Third, we evaluate efficiency: can \algName train models that are more efficient than the teacher models? Fourth, we evaluate action agreement: how often do the action head and the reasoning head output the same action given the same state and prompt? Fifth, we measure the impact of the reasoning head, DAgger training, and goal generation on the performance and generalization capabilities of \algName. Figure~\ref{fig:qual_example} shows a qualitative example of \algName compared to the baselines.

\subsection{Experimental Setting}
\label{sec:experiments_setup}
We evaluate \algName in two environments for embodied AI training: \textit{BabyAI-Text} and \textit{Manipulation}. For both environments, we provide a more detailed description of the tasks and goals in Appendix~\ref{app:environment_settings}. In both environments, \algName is trained on a set of training goals and evaluated on a separate set of evaluation goals. We repeat each experiment $3$ times with different random seeds.

\minisection{BabyAI-Text.} Proposed by \citet{zhou2023large} and based on the original BabyAI environment~\cite{hui2020babyai}, the environment leverages the original BabyAI’s procedurally generated minigrid, where an agent navigates and interacts with objects via $6$ low-level text commands: turn left, turn right, go forward, pick up, drop, and toggle. As mentioned in Section~\ref{sec:preliminaries}, our model represents System 2 and does not output low-level actions. Rather, it outputs high-level actions, e.g. \textit{``go to the red key''},while the low-level actions are executed by hand-scripted heuristics. The agent has access to partial observations represented as textual descriptions. The environment has a set of tasks introduced in the original environment. In this paper, we train one model for each of four tasks: \textit{goto}, in which the agent must navigate to a specified object; \textit{pickup}, in which the agent must pick up a specified object; \textit{pickup and drop}, in which the agent must pick up one object and place it near another; and \textit{open}, in which the agent must open a locked door using the correct key.

\minisection{Manipulation.} Originally proposed by \citet{ahn2022can}, in this environment a robotic arm is tasked with rearranging colored bowls and boxes on a table. As in BabyAI, the agent receives text-based observations and selects high-level actions, while hand-scripted heuristics handle low-level control. Tasks include arithmetic constraints, color-based negation, and load balancing, forcing the agent to reason over these specifications. 

For both environments, we use the same pre-trained model as a starting point for \algName: Qwen3 with 0.6B parameters. For the teacher, we use Qwen3 30B (with 3B active parameters)~\cite{yang2025qwen3}. For BabyAI-Text, we train a model for each task. By contrast, for Manipulation we train a model for all tasks in that environment. The complete list of hyperparameters for each environment is shown in Appendix~\ref{app:environment_settings}. We compare \algName with the corresponding LLM teacher and the pre-trained SLM used to initialize our model. Moreover, we compare \algName against the state-of-the-art distillation approach PRISM~\cite{ravichandran2025distilling}. Since the dual-head architecture is orthogonal to the PRISM training procedure, we augment the PRISM baseline with the same architecture. The main differences between \algName and PRISM are \algName’s on-policy, DAgger-style training procedure. Finally, we compare the full \algName algorithm to several ablations to justify key design decisions. 

In all experiments, we assume that the teacher model provides the optimal supervision available to the student. Although the teacher itself struggles in more complex environments, we treat its performance as the practical upper bound for the distillation objective.

\begin{table*}
  \centering
  \scalebox{1.0}
  {
  \begin{tabular}{lccc}
       \toprule
                                  & LLM (teacher)             & SLM (pre-trained)   & \textbf{\algName (Ours)}  \\
       \midrule
       FLOPs / action (TFLOP)           & $\phantom{00}2.16$         & $\phantom{00}0.43$             & $\mathbf{0.35}$           \\
       Memory traffic / action (GB)     & $224.70$                   & $172.80$                       & $\mathbf{2.40}$            \\
       \bottomrule
  \end{tabular}
  }
  \caption{\textbf{Inference efficiency} on the BabyAI \textit{open} task, reported per action and averaged over the evaluation episodes. We report FLOPs and parameter memory traffic, both independent of the inference runtime and hardware. For this task, the teacher is Qwen3 30B, which is a Mixture-of-Experts model with $\approx\!3$B active parameters; FLOPs and traffic are computed on the active-parameter count. Section~\ref{sec:experiments_efficiency} details the methodology.}
  \label{tab:inference}
\end{table*}

\subsection{Overall Effectiveness}
\label{sec:experiments_performance}
Table~\ref{tab:training_performance} summarizes the overall performance of \algName compared to state-of-the-art approaches in the training environments. As shown, \algName achieves performance approaching the teacher's while being more computationally efficient (see Table~\ref{tab:inference}). Notably, the pre-trained SLM achieves a 0\% success rate across all tasks. This result highlights the limited capabilities of such models in embodied AI settings: the SLM, which is trained to have general, broad knowledge not specific to embodied AI tasks, often fails to correctly interpret the task or environment state, hallucinates invalid actions, or enters infinite reasoning loops. Although \algName is primarily designed to improve generalization, the results show that even within the training tasks, the on-policy online training approach and the dual-head architecture contribute to overall performance.

\subsection{Generalization Performance}
\label{sec:experiments_generalization}
Table~\ref{tab:evaluation_performance} summarizes the performance of our approach using the evaluation tasks, compared with PRISM, the undistilled SLM, and the teacher LLM. These evaluation tasks have goals that are unseen during training and are generally more challenging than the training ones. A detailed description of the evaluation tasks is provided in Appendix~\ref{app:environment_settings}. Consistent with the results described in Section~\ref{sec:experiments_performance}, the undistilled SLM fails to produce meaningful interactions with the environment, achieving a 0\% success rate. Although the overall success rates are lower than those in Section~\ref{sec:experiments_performance} due to the increased difficulty of the evaluation tasks, Table~\ref{tab:evaluation_performance} shows that \algName outperforms the PRISM baseline while approaching the teacher's performance, despite not being explicitly trained on these goals. These results demonstrate that on-policy, online distillation not only improves overall performance but, more importantly, enhances the generalization capabilities of the SLM. Section~\ref{sec:experiments_ablations} examines how the dual-head approach contributes to the generalization capability of the model.

\begin{table*}
    \centering
    \scalebox{0.9}
    {
    \begin{tabular}{lcccc}
         \toprule
         Evaluation Environment            & \textbf{\algName (Ours)}         &  No reasoning    & No goal generation       & No online  \\
         \midrule 
         BabyAI-Text // goto               & $\mathbf{\phantom{0}69.33 \pm \phantom{0}5.45}$              & $\phantom{0}51.33 \pm \phantom{0}8.17$     &  $\phantom{0}64.00 \pm \phantom{0}5.71$   & $\phantom{0}59.00 \pm \phantom{0}6.37$        \\
         BabyAI-Text // pickup             & $\mathbf{\phantom{0}58.33 \pm \phantom{0}9.03}$    & $\phantom{0}40.00 \pm 16.31$               &  $\phantom{0}57.66 \pm \phantom{0}2.62$   & $\phantom{0}46.50 \pm \phantom{0}2.50$        \\
         BabyAI-Text // pickup and drop    & $\mathbf{\phantom{0}45.33 \pm \phantom{0}8.05}$    & $\phantom{0}37.00 \pm \phantom{0}8.60$     &  $\phantom{0}40.00 \pm \phantom{0}3.74$   & $\phantom{0}39.33 \pm \phantom{0}3.09$        \\
         BabyAI-Text // open               & $\mathbf{\phantom{0}25.66 \pm \phantom{0}5.73}$    & $\phantom{0}15.66 \pm 10.66$               &  $\phantom{0}21.33 \pm \phantom{0}6.23$                       & $\phantom{0}15.50 \pm \phantom{0}1.50$        \\
         \midrule
         Manipulation                      & $\mathbf{\phantom{0}65.00 \pm \phantom{0}4.50}$    & $\phantom{0}49.66 \pm \phantom{0}1.02$    &  $\phantom{0}43.66 \pm \phantom{0}5.79$   & $\phantom{0}49.25 \pm \phantom{0}1.75$        \\
         \bottomrule
    \end{tabular}
    }
    \caption{\textbf{Ablation study of \algName on the evaluation tasks}. We perform an ablation study by removing key components of \algName to evaluate their individual contributions. The results show that the complete method, combining all proposed components, achieves the best overall performance. Furthermore, they indicate that the dual-head architecture is the most influential component, yielding the largest performance improvement among all ablated variants. For all the variants, we use only the action-head (inference mode (1)).
}
    \label{tab:ablation_performance}
\end{table*}

\subsection{\algName Efficiency}
\label{sec:experiments_efficiency}
Table~\ref{tab:inference} reports the inference cost of \algName, the undistilled SLM, and the teacher LLM. We measure cost in floating-point operations (FLOPs) and memory traffic per action rather than wall-clock latency, so that the comparison is independent of the inference runtime and hardware. We focus on inference mode (1), described in Section~\ref{sec:hummingbird_inference}, because it is \algName’s primary deployment mode. We emphasize that, with inference mode (1), \algName does not need to output the entire reasoning trace; instead, reasoning supervision provides an auxiliary training signal that improves action prediction. Both the teacher LLM and the undistilled SLM must generate their complete reasoning traces before an action can be executed, so their cost grows with the number of generated tokens: for a model with $P$ active parameters, a prompt of $L$ tokens and a reasoning trace of $N$ tokens, the compute is approximately $2P(L+N)$ FLOPs, and the parameter memory traffic is approximately $P \cdot b \cdot (1+N)$ bytes, since the weights must be re-read from memory at every one of the $N$ autoregressive decoding steps. In contrast, the dual-head architecture of \algName predicts the action with a single, non-autoregressive forward pass over the prompt (for inference mode~(1) described in Section~\ref{sec:hummingbird_inference}): its cost is $2P_{\text{s}}L$ FLOPs and $P_{\text{s}} \cdot b$ bytes of traffic, independent of the reasoning length $N$, as the action head never generates tokens. On the BabyAI \textit{open} task, this yields a $6.2\times$ reduction in FLOPs and a $93.6\times$ reduction in memory traffic relative to the teacher. The memory-traffic gap is the larger of the two because autoregressive decoding is memory-bound: the teacher re-reads its full active-parameter set once per generated token, whereas \algName reads its weights only once per action.

\begin{figure}
    \centering
    \includegraphics[width=0.75\linewidth]{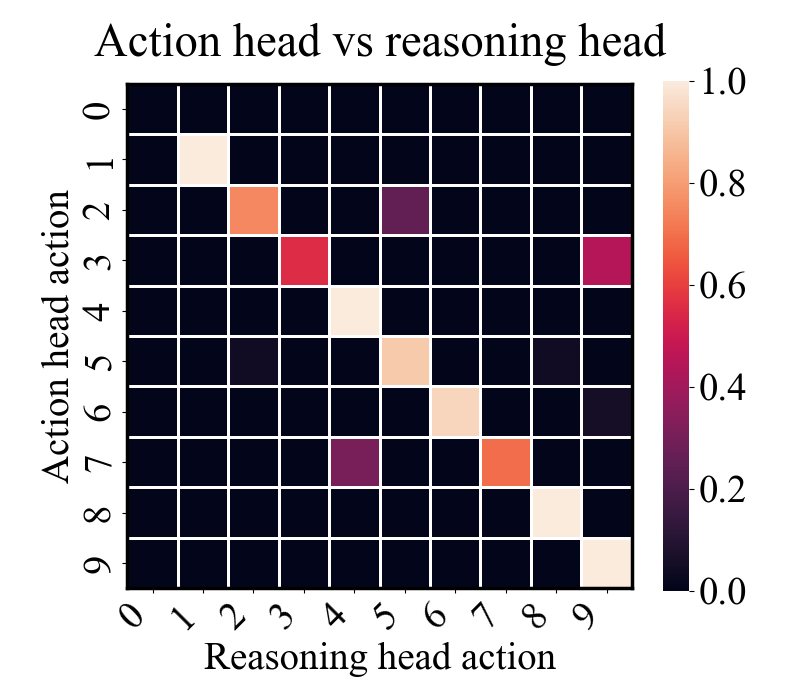}
    \caption{\textbf{Confusion matrix} illustrating the agreement between the action head and the reasoning head. Perfect agreement corresponds to a diagonal matrix. Overall, the two heads predict the same action in 88.1\% of the evaluated states, with disagreements occurring primarily in high-entropy states where multiple actions are plausible.}
    \label{fig:agreement}
\end{figure}

\subsection{Agreement Between the Action and Reasoning Heads}
\label{sec:experiments_agreement}
Due to the parallel dual-head architecture of \algName, a natural question is how often the reasoning head predicts a different action from the action head. Although Section~\ref{sec:hummingbird_inference} identifies inference mode (1) as the most effective inference strategy, the agreement between the two heads becomes particularly important for inference modes (2) and (3). Figure~\ref{fig:agreement} shows that the reasoning and action heads agree on the predicted action in 88.1\% of the evaluated states in the Manipulation environment. Disagreements occur mainly in states in which the model exhibits high uncertainty. In particular, for high-entropy states in which multiple actions are plausible, we observe that the two heads often predict different yet reasonable actions. We see similar results in BabyAI \textit{open} task, with an agreement rate of 81.2\%. However, if we let the reasoning head drive the behavior of the agent instead of the action head, the performance drops from 65.0\% to 50.3\%. This means that the action head is generally faster and easier to train than the reasoning head, underscoring the importance of inference mode (1). 

\subsection{Ablation Studies}
\label{sec:experiments_ablations}
In this section, we present ablation studies to justify the design decisions underlying \algName. For all ablations, we use the evaluation tasks. Table~\ref{tab:ablation_performance} summarizes the results. 

\minisection{No reasoning.} For this ablation, we remove the reasoning head and train only the action head. The table shows that the dual-head architecture improves overall performance. This result supports the hypothesis that the loss in Equation~\ref{eq:reasoning_loss} regularizes the action head. When the model is trained using only the action head -- and therefore Equation~\ref{eq:action_loss} as the sole loss -- it loses part of its reasoning ability. 

\minisection{No goal generation.} Consistent with the results reported by \citet{ravichandran2025distilling}, generating diverse goals and/or tasks is essential for generalization. Table~\ref{tab:ablation_performance} shows that, in most of the tasks, without goal generation during training the model overfits to the training tasks and, even with the dual-head architecture, it is not able to generalize to unseen goals.

\minisection{No online training.} The last column of Table~\ref{tab:ablation_performance} shows the importance of the DAgger-style training: letting the agent explore during training increases the performance of the agent on most complex tasks. This result, together with the results in Table~\ref{tab:evaluation_performance}, supports our hypothesis that state-of-the-art approaches suffer when embodied AI policies are distilled from data collected exclusively by the teacher. By contrast, \algName uses the student to collect data, then uses the teacher to correct the resulting on-policy rollouts.

\section{Discussion, Limitations, and Future Work}
\label{sec:conclusion}

In this paper, we presented \algNameLong (\algName), a distillation approach that leverages a dual-head architecture and an on-policy online learning framework to train small action models that can be deployed at runtime for embodied AI tasks. Our experiments show that \algName achieves state-of-the-art distillation performance and trains models that perform similarly to the teacher, while being more efficient.

\minisection{Discussion.} \algName demonstrates that it is possible to compress and distill the reasoning capabilities of a large language model into a very efficient and non-autoregressive small action model. This will enable the use of efficient models that can be prompted by the user and can reason about embodied AI tasks. A potential application is game AI. \algName could enable natural-language interactions with online non-player characters at runtime using models that run efficiently on resource-constrained consumer gaming consoles.

\minisection{Limitations.} Our findings show that \algName depends on a teacher model that is assumed to behave optimally on the training tasks. Although \algName can work regardless of the teacher's type and architecture, we argue that this is a strong assumption, and developers need to thoroughly test which teacher model performs best on the given task before using \algName. Moreover, our experiments showed that the action head and the reasoning head are not always in agreement, making inference mode (3) described in Section~\ref{sec:hummingbird_inference} risky for developers. Finally, compared to state-of-the-art approaches like PRISM that use the teacher to collect rollouts, on-policy online training incurs a training overhead: training with teacher rollouts is more efficient than training with student rollouts. However, we argue that the improvement in generalization outweighs this additional training cost.

\minisection{Future Works.} Our work highlights several directions for future research. (1) The dual-head approach suggests that a small action model can encode reasoning in its weights. Further study of this phenomenon could lead to more efficient, lower-cost language models. (2) The agreement experiments in Section~\ref{sec:experiments_agreement} show that, although the dual-head architecture supports multiple inference modes, the action and reasoning heads do not always agree. Reasoning supervision can regularize the action head, but Equation~\ref{eq:reasoning_loss} may be a suboptimal method for distilling reasoning. Advanced techniques such as GKD may further improve distillation~\cite{agarwal2024policy}. A better combination of the action and reasoning losses could therefore improve \algName’s performance. (3) Our experiments were conducted in simulation environments; future work will deploy \algName in real-world applications such as video games.

\bibliography{main.bib}


\clearpage
\appendix
\onecolumn
\setcounter{secnumdepth}{1}
\section{Related Work}
\label{app:related}
Training on-device Small Language Models (SLMs) and Small Action Models (SAMs) has recently attracted growing interest within the research community, highlighting their potential for embodied AI applications. In this section, we provide a brief overview of the most relevant literature in this area.

\minisection{LLM-based embodied AI.} A growing body of work has demonstrated that LLMs are powerful tools for a wide range of embodied AI applications~\cite{ahn2022can,huang2022language,kannan2024smart,sharan2023llm}. However, these approaches primarily rely on pre-trained, off-the-shelf, closed-source, and extremely large LLMs, such as GPT, Gemini, and similar systems~\cite{singh2025openai,geminiteam2023gemini}. Although highly effective, these models are often too large to deploy directly on embodied AI systems and typically rely on reliable, high-bandwidth network infrastructure for inference. Consequently, their applicability is limited in latency-sensitive or resource-constrained settings. Our work aligns with the recent trend of adapting small models that can be executed directly on-device, enabling efficient embodied AI while maintaining strong performance and generalization.

\minisection{LLM distillation.} LLM distillation aims to transfer the capabilities of LLMs -- particularly their contextual understanding and reasoning abilities -- to smaller models~\cite{gemmateam2025gemma}. Existing approaches span supervised fine-tuning~\cite{vicuna2023,wu2024lamini}, reinforcement learning~\cite{bai2022constitutional,cui2023ultrafeedback}, and self-distillation~\cite{liu2024evolving,hubotter2026reinforcement}. While most methods rely on fixed, static datasets, an emerging line of work leverages the teacher LLM to generate both queries and corresponding answers~\cite{agarwal2024policy}. These approaches have been shown to improve performance while, more importantly, enhancing generalization and reasoning capabilities compared with distillation from static datasets alone. Our work follows this direction in the context of embodied AI, demonstrating that concepts from imitation- and reinforcement-learning research can be effectively integrated into the LLM distillation process.

\minisection{LLM distillation for embodied AI.} A growing body of research has focused on distilling LLMs into SLMs and SAMs for complex decision-making tasks~\cite{yin2023lumos,kong2024tptu}. Our work builds upon a recent distillation approach for on-device embodied AI: PRISM. Proposed by \citet{ravichandran2025distilling}, PRISM distills planning capabilities from LLMs into on-device SLMs by automatically generating tasks that the teacher subsequently solves to construct an offline training dataset. In contrast, our approach performs on-policy distillation by collecting trajectories directly from the student as it interacts with the environment, improving generalization. Furthermore, approaches like PRISM distill LLMs into SLMs while preserving the original text-only output modality. In contrast, we demonstrate that a dual-head architecture, consisting of an action head and a reasoning head, improves both task performance and generalization.

\section{The \algName Algorithm}
\label{app:algorithm}
\algName uses a DAgger-like~\cite{ross2011reduction} training approach to handle exploration and generalization. Algorithm~\ref{alg:hummingbird} in Appendix~\ref{app:algorithm} shows the entire training loop.
\begin{algorithm}
\caption{\algName Algorithm}
\label{alg:hummingbird}
    \begin{algorithmic}
    \Require teacher $\pi_\text{LLM}$, pre-trained student $\pi_\text{SAM}$, environment $\mathcal{E}$, goal generation prompt $p_g$, goal variation prompt $p_v$, dataset $D$.
    \For {$N$ episodes}
        \State Draw $u \sim \text{Uniform}(0,1)$
        \State Sample initial state $s \sim \mathcal{E}$
        \If{$u \le \gamma$}
            \State Sample a new goal $g \sim \mathcal{E}$ \Comment{Sample a goal from the environment}
        \Else
            \State Sample a new goal $g \sim \pi_\text{LLM}(s, p_g)$ \Comment{Sample a goal using the teacher}
        \EndIf
        \State Create a variation $\hat{g} \sim \pi_\text{LLM}(g, p_v)$ \Comment{Create a variation of the goal}
        \State Initialize rollout dataset $R = \emptyset$
        \For {$T$ timesteps} \Comment{Episode loop}
            \State Draw $u \sim \text{Uniform}(0,1)$
            \If{$u \le \beta$}
                \State Sample an action $a \sim \pi_\text{LLM}(s, \hat{g})$ \Comment{Sample an action from the teacher}
            \Else
                \State Sample an action $a \sim \pi_\text{SAM}(s, \hat{g})$ \Comment{Sample an action from the student}
            \EndIf
            \State Add the action to the rollout dataset $R = R \cup \{s, a\}$
            \State Execute action a in the environment and sample the next state $s \sim \mathcal{E}(a)$
        \EndFor
        \State Obtain $\{a_i^*, r_i^*\}$ from the teacher $\{a_i^*, r_i^*\} \sim \pi_\text{LLM}(s_i, \hat{g})$ for $(s_i, a_i) \in R$ \Comment{Obtain the teacher’s corrected action}
        \State Update the training dataset $D = D \cup \{s, a^*, r^*, \hat{g}\}$ 
        \State Train $\pi_\text{SAM}$ with Equation \ref{eq:full_loss}
    \EndFor
    \end{algorithmic}
\end{algorithm}

\section{Experimental Settings}
\label{app:environment_settings}
In this study, we use two environments: BabyAI-Text and Manipulation. In this section, we provide detailed descriptions of the experimental settings.

\subsection{BabyAI-Text}
\label{app:baby_ai}
Proposed by \citet{zhou2023large} and based on the original BabyAI~\cite{hui2020babyai}, the environment leverages the procedurally generated MiniGrid environment used in the original benchmark, where an agent navigates and interacts with objects via $6$ low-level text commands: turn left, turn right, go forward, pick up, drop, and toggle. As mentioned in Section~\ref{sec:preliminaries}, our model represents System 2 and does not output low-level actions. Rather, it outputs high-level actions, e.g. \textit{``go to the red key''}, while the low-level actions are executed by hand-scripted heuristics, which are delivered as part of the environment. The agent has access to partial observations represented as textual descriptions. The environment has a set of tasks introduced in the original environment. The tasks we use in this study are:
\begin{itemize}
    \item \textit{goto}: the agent must navigate to a specified object;
    \item \textit{pickup}: the agent must pick up a specified object;
    \item \textit{pickup and drop}: the agent must pick up one object and place it near another object; and
    \item \textit{open}: the agent must open a locked door using the correct key.
\end{itemize}
Since we use BabyAI-Text as a toy problem for \algName, we train a separate model for each task. Each task has a set of predefined goals. We use some of these goals for training, and we reserve the remaining goals for testing. Table~\ref{tab:babyai_goals} summarizes the set of goals used in this study. 

For the observation space, we list all the objects the agent can see and their distances. Prompts~\ref{prompt:baby_ai_state}, ~\ref{prompt:baby_ai_goal_variation}, and~\ref{prompt:baby_ai_goal_generation} provide the state, goal-variation, and goal-generation prompts, respectively.

Table~\ref{tab:babyai_hyper} lists the hyperparameters used for this environment.

\begin{promptbox}{State Prompt}{baby_ai_state}
\ttfamily
You are a navigation agent. 

\bigskip

Available actions:

- ```goto <object>```: navigate to an object (e.g. ```goto red key```)

- ```explore```: search for objects not in view

- ```pickup```: pick up object 1 step forward

- ```drop```: drop held object

- ```toggle```: interact with object in front (open doors, etc.)

\bigskip

IMPORTANT: If the goal asks you to pick up an object, you have to go to the object first and then output ```pickup```. If the object is 1 STEP FORWARD you, you can pick it up. Not right or left.
First reason about the plan, and then output the action.

\bigskip

Rules:

- To pick up an object, first ```goto``` it, then ```pickup``` when 1 step forward

- Doors are locked — get the matching key first, then ```toggle``` to open

- Output exactly 1 action wrapped in ```

Reason about your plan, then output the action.

\bigskip

Current Task: \{task\}.

Previous Action: \{previous action\}.

Current Observation: \{state\}.
\end{promptbox}

\begin{promptbox}{Goal Variation Prompt}{baby_ai_goal_variation}
\ttfamily
Create variations of the following goal. Do not copy my example, but use it as inspiration. Try to create different variations,
do not replicate the structure, but take it as inspiration. IMPORTANT: You always need to have a VERB and an ARGUMENT. You can add everything you want in the middle. 

\bigskip

IMPORTANT: the meaning should be preserved. So, if the goal says ```go to a blue key```, you need to have the blue key in the goal.

\bigskip

SUGGESTION: Change VERBS, WORDS, whatever YOU LIKE, but keep the meaning.

\bigskip

Your output should be in this format: ´´´New Goal:\{new goal\}´´´. Only this. Be concise and specific; do not tell me anything else. IMPORTANT: Only one variation, not more.

\bigskip

Here is an example:
´´´New goal: get me the blue key´´´

\bigskip

Here is the old goal that you have to change:

\bigskip

Old Goal: \{old goal\}
\end{promptbox}

\begin{promptbox}{Goal Generation Prompt}{baby_ai_goal_generation}
\ttfamily
You are a task generator for the BabyAI navigation environment.

\bigskip

Environment:

- A grid-based world with rooms and corridors.

- The agent can navigate, pick up objects, drop objects, and toggle doors/objects.

- Objects in the environment include:

\quad  - Keys: [red key, blue key, green key, yellow key, purple key, grey key]
  
\quad  - Balls: [red ball, blue ball, green ball, yellow ball, purple ball, grey ball]
  
\quad  - Boxes: [red box, blue box, green box, yellow box, purple box, grey box]
  
\quad  - Doors: [red door, blue door, green door, yellow door, purple door, grey door]

- Doors are locked and require the matching color key to open.

- The agent has first-person perspective and can only see objects in its current view.

\bigskip

High-level actions available:

- ```goto <object>```: Navigate to a specific object (e.g. "goto red key")

- ```explore```: Explore the environment to find objects

- ```pickup```: Pick up the object in front of you (must be 1 step forward)

- ```drop```: Drop the object you're holding

- ```toggle```: Open/close doors or interact with objects in front of you

\bigskip

Task requirements:

- Each task must be feasible in this environment.

- Tasks should describe navigation goals, object manipulation, or door interactions.

- Tasks can involve going to objects, picking them up, opening doors, or combinations.

- Do not introduce objects or actions that are not described above.

\bigskip

Examples of valid tasks:

- go to the red key

- pick up the blue ball

- open the green door

- go to the yellow box

- get the purple key and open the purple door
{examples}

\bigskip

Generate ONE new task that is distinct from the examples. Wrap the goal in ```. Be VERY CREATIVE but keep it simple and achievable.

\bigskip

Output format:
```New task: \{task description\}```
\end{promptbox}

{
\renewcommand{\arraystretch}{1.5}
\begin{table}
    \centering
    \rowcolors{2}{gray!20}{white}
    \begin{tabular}{l p{0.4\textwidth} p{0.4\textwidth}}
         \toprule
         \rowcolor{gray!20}
         Task & Training Goals & Testing Goals \\
         \midrule
         \textit{goto} &  Go to [one of yellow, red, and blue] [one of box, key, and ball] &  [one of move, reach, head] to [one of green, grey, ``the color of a lemon'', ``the color of the sky''] [one of box, key, and ball] \\
         \textit{pickup} &  Pickup [one of yellow, red, and blue] [one of key, and ball] &  [one of grab, collect, take, get, fetch] to [one of green, grey, ``the color of a lemon'', ``the color of the sky''] [one of box, key, and ball] \\
         \textit{pickup and drop} &  Pickup [one of yellow, red, and blue] [one of key, and ball] and put it close to [one of yellow, red, and blue] [one of key, and ball] &  [one of grab, collect, take, get, fetch] to [one of green, grey, ``the color of a lemon'', ``the color of the sky''] [one of box, key, and ball] and [one of place, set, drop] close to [one of green, grey, ``the color of a lemon'', ``the color of the sky''] [one of box, key, and ball] \\
         \textit{open} &  Open [one of yellow, red, and blue] door &  [one of open, and unlock] a [one of green, grey, ``the color of a lemon'', ``the color of the sky''] door \\
         \bottomrule
         
    \end{tabular}
    \caption{\textbf{Goals used in the BabyAI-Text environment.} The ``\textit{Training Goals}'' column refers to the possible tasks we use during training, while the ``\textit{Testing Goals}'' are the goals we use during evaluation.}
    \label{tab:babyai_goals}
\end{table}
}

\begin{table}
    \centering
    \begin{tabular}{lr}
         \toprule
         Hyperparameter & Value \\
         \midrule
         learning rate                              & $10^{-4}$ \\ 
         nr episodes between updates                & $10$ \\
         student batch size                         & $8$ \\
         nr epochs per update                       & $3$ \\
         probability of goal generation $1 - \gamma$    & $0.5$ \\
         exploration $\beta$                        & $1.0$ \\
         $\beta$ decay                              & $0.95$ \\
         $\beta$ min                                & $0.0$ \\
         temperature $T$                            & $2$ \\
         $\lambda$                                  & $0.5$ \\
         $\alpha$                                   & $0.7$ \\
         $K$                                       & $32$ \\
         \bottomrule
    \end{tabular}
    \caption{\textbf{Hyperparameters used for the experiments in the BabyAI-Text environment.}}
    \label{tab:babyai_hyper}
\end{table}

\subsection{Manipulation}
\label{app:manipulation}
Originally proposed by \citet{ahn2022can}, this environment tasks a robotic arm to rearrange colored bowls and boxes on a table. Similarly to BabyAI, in this environment, the agent performs high-level actions, while low-level actions are handled by hand-scripted heuristics. Tasks include arithmetic constraints, color-based negation, and load balancing, forcing the agent to reason over these specifications. Examples of training and testing tasks are shown in Table~\ref{tab:man_goals}. Unlike BabyAI-Text, in this environment we train a single agent for all training tasks and evaluate it across all testing tasks.  

For the observation space, we list all the objects the agent can see and their distances. Prompts~\ref{prompt:man_state}, ~\ref{prompt:man_goal_variation}, and~\ref{prompt:man_goal_generation} provide the state, goal-variation, and goal-generation prompts, respectively.

Table~\ref{tab:man_hyper} lists the hyperparameters used for this environment.

\begin{promptbox}{State Prompt}{man_state}
\ttfamily
You are an arm-robot manipulator AI that needs to move objects on a table.

\bigskip

The objects that are in the current environment are described in the state. You can do only two actions: pick and place. You can pick any object in the scene, and you can place the object that you just picked in another object. For example: ```pick: green block, place: green bowl```. First, reason step by step about what you should do. Then, write only 1 action consisting of pick and place. When you are done, output ```done```. Try to fulfill the goal, and when you are done with it, output the done action. You have to output only 1 action! Not a sequence of actions. IMPORTANT! Wrap the action in ```, otherwise it is not valid.

\bigskip

Regardless of the reasoning, always write the action.

\bigskip

Current Task: \{task\}.

Previous Action: \{previous action\}.

Current Observation: \{state\}.
\end{promptbox}

\begin{promptbox}{Goal Variation Prompt}{man_goal_variation}
\ttfamily
You are generating a linguistic variation of a robotic manipulation goal. The new goal must require EXACTLY the same actions to complete.

\bigskip

Original goal: ```\{prompt\}```

\bigskip

Create ONE variation using these techniques:

- Different verbs: put/place/move/drop/transfer/stick

- Different sentence structure: "Put X in Y" → "Y should have X" → "X goes in Y" → "Move X into Y"

- Casual/short forms: "put blue block in yellow bowl" → "blue into yellow" → "blue block, yellow bowl"

- Passive voice: "The yellow bowl should contain all blocks"

- Questions: "Can you put the blue block in the green bowl?"

\bigskip

Rules:

- The SUCCESS CONDITION must be identical (same objects, same targets)

- Do NOT just swap one word - restructure the sentence

- Keep it short and natural

- Colors must stay the same

\bigskip

Output ONLY: ```New Goal: \{your variation here\}```
\end{promptbox}

\begin{promptbox}{Goal Generation Prompt}{man_goal_generation}
\ttfamily
You are a task generator for a robotic pick-and-place environment.

\bigskip

Environment:

- Robotic arm over a table

- 3 blocks: blue, yellow, green (one of each)

- 3 bowls: blue, yellow, green (one of each)

- Robot picks blocks and places them in bowls

\bigskip

Already generated (DO NOT repeat or closely copy):
\{examples\}

\bigskip

Generate ONE new task testing a DIFFERENT skill than the examples above.

\bigskip

Skills to cover (pick one not well-represented in examples):

1. MATCHING: same colors together (blue block in blue bowl)

2. MISMATCHING: different colors (each block in a non-matching bowl)

3. EXCEPTIONS: all blocks except one (put all except green)

4. SUBSETS: specific blocks only (only blue and yellow)

5. DISTRIBUTION: spread blocks (one block per bowl)

6. GROUPING: some together, some separate (blue alone, others together)

7. CONDITIONAL: if-then logic (if blue is in green bowl, put yellow in blue bowl)

8. COUNTING: numerical constraints (exactly 2 blocks in one bowl)

9. NEGATION: what NOT to do (don't put blue in blue bowl)

10. ORDERING: sequential placement (first yellow, then blue into same bowl)

\bigskip

Rules:

- Must be achievable with 3 blocks and 3 bowls

- Describe the goal state, not actions

- Keep it short (under 15 words)

- Be specific enough to verify success/failure

\bigskip

Output ONLY: ```New task: \{your task here\}```
\end{promptbox}

{
\renewcommand{\arraystretch}{1.5}
\begin{table}
    \centering
    \rowcolors{2}{gray!20}{white}
    \begin{tabular}{p{0.45\textwidth} p{0.45\textwidth}}
        \toprule
        \rowcolor{gray!20}
        Training Task & Objects \\
        \midrule
        Put all the blocks  & in the yellow/green/red bowl \\
        Give every bowl     & an odd number of blocks; all the blocks of the same color \\
        Drop the yellow/blue/green block & in the yellow/blue/green bowl \\
        Put only the blue and green/yellow and blue/green and yellow & in the yellow/blue/green bowl \\
        Put all blocks except the blue/green one & in the yellow/green bowl \\
        Spread all the blocks so each bowl has & one block \\
        Fill the [blue/yellow] bowl with & non-yellow blocks; blocks of other colors. \\
        \midrule
        \rowcolor{gray!20}
        Evaluation Task & Objects \\
        \midrule
        Put exactly one block & in each/every bowl \\
        Position all blocks except the yellow one & in the blue/green/yellow bowl \\
        Fill the green bowl with & non-green blocks only; blocks that don't match its color \\
        No block should be & in its matching bowl; in a bowl of the same color \\
        \bottomrule
         
    \end{tabular}
    \caption{\textbf{Goals used in the Manipulation environment.} The ``\textit{Training Goals}'' set contains the possible tasks we use during training, while the ``\textit{Testing Goals}'' are the goals we use during evaluation. During evaluation, we also sample an out-of-distribution starting state.}
    \label{tab:man_goals}
\end{table}
}

\begin{table}
    \centering
    \begin{tabular}{lr}
         \toprule
         Hyperparameter & Value \\
         \midrule
         learning rate                                      & $10^{-4}$ \\ 
         number of episodes between updates                 & $50$ \\
         student batch size                                 & $4$ \\
         number of epochs per update                        & $5$ \\
         probability of goal generation $1 - \gamma$            & $0.3$ \\
         exploration $\beta$                                & $1.0$ \\
         $\beta$ decay                                      & $0.95$ \\
         $\beta$ min                                        & $0.0$ \\
         temperature $T$                                    & $2$ \\
         $\lambda$                                          & $0.5$ \\
         $\alpha$                                           & $0.7$ \\
         $K$                                                & $32$ \\
         \bottomrule
    \end{tabular}
    \caption{\textbf{Hyperparameters used for the experiments in the Manipulation environment.}}
    \label{tab:man_hyper}
\end{table}

\end{document}